\documentclass[letterpaper]{article} % DO NOT CHANGE THIS
\usepackage{aaai2027}  % DO NOT CHANGE THIS
\usepackage[hyphens]{url}  % DO NOT CHANGE THIS
\usepackage{graphicx} % DO NOT CHANGE THIS
\usepackage{natbib}  % DO NOT CHANGE THIS AND DO NOT ADD ANY OPTIONS TO IT
\usepackage{caption} % DO NOT CHANGE THIS AND DO NOT ADD ANY OPTIONS TO IT
\usepackage{algorithm}
\usepackage{algorithmic}

\usepackage{amsmath}
\usepackage{amssymb}
\usepackage{booktabs}
\usepackage[table]{xcolor}
\newcommand{\pathoshade}{\cellcolor{gray!20}}
\usepackage{multirow}

\usepackage{newfloat}
\usepackage{listings}
\DeclareCaptionStyle{ruled}{labelfont=normalfont,labelsep=colon,strut=off} % DO NOT CHANGE THIS
\floatstyle{ruled}
\newfloat{listing}{tb}{lst}{}
\floatname{listing}{Listing}

\usepackage{booktabs}

\title{Beyond Pixels: Hierarchical Prototype Reasoning for Efficient Few-Shot Whole-Slide Segmentation}

\author{
    Jiusong Ge\textsuperscript{\rm 1},
    Qidong Liu\textsuperscript{\rm 1}\corresponding,
    Mingzhao He\textsuperscript{\rm 1},
    Ke Wang\textsuperscript{\rm 2},
    Di Zhang\textsuperscript{\rm 1},
    Chunze Yang\textsuperscript{\rm 1},\\
    Lei Wu\textsuperscript{\rm 1},
    Junbo Lu\textsuperscript{\rm 1},
    Ye Li\textsuperscript{\rm 6},
    Huazhu Fu\textsuperscript{\rm 3},
    Chen Li\textsuperscript{\rm 4,1}\corresponding,
    Zeyu Gao\textsuperscript{\rm 5}\corresponding
}

\affiliations{
    \textsuperscript{\rm 1}School of Computer Science and Technology,
    Xi'an Jiaotong University\\
    \textsuperscript{\rm 2}Department of Transmedia Art,
    Xi'an Academy of Fine Arts\\
    \textsuperscript{\rm 3}Institute of High Performance Computing,
    Agency for Science, Technology and Research\\
    \textsuperscript{\rm 4}Institute of Intelligent Medicine,
    Chinese Academy of Medical Sciences\\
    \textsuperscript{\rm 5}Department of Oncology,
    University of Cambridge\\
    \textsuperscript{\rm 6}School and Hospital of Stomatology,
    Xi'an Jiaotong University\\
    jiusongge@stu.xjtu.edu.cn, liuqidong@xjtu.edu.cn, cli@xjtu.edu.cn, zg323@cam.ac.uk
}

\begin{document}

\maketitle

\begin{abstract}

Accurate tissue segmentation in whole-slide images (WSIs) is essential for quantitative pathological analysis, but obtaining dense annotations for gigapixel slides is prohibitively expensive. Few-shot segmentation can alleviate this burden, yet applying existing pixel-level methods to WSIs requires expensive sliding-window inference and provides limited modeling of slide-wide tissue organization.
To address these challenges, we propose \textbf{Patho-HPR$^2$}, 
an efficient few-shot segmentation framework for complete WSIs. 
It replaces dense pixel-level inference with \textbf{H}ierarchical 
\textbf{P}rototype \textbf{R}easoning and lightweight boundary 
\textbf{R}efinement.
Unlike conventional pixel-level segmentation approaches, Patho-HPR$^2$ reformulates WSI segmentation as a patch-level reasoning problem and achieves fine-grained prediction through subsequent boundary refinement. The framework introduces two complementary reasoning levels: patch-level prototype reasoning and adaptive region-level prototype reasoning, which capture fine-grained morphological information and spatially coherent tissue structures, respectively. The two levels are integrated through hierarchical fusion to generate complete WSI-level predictions, while an image-guided boundary refinement strategy is employed to reduce boundary errors caused by patch reconstruction. 
Extensive experiments across 11 tissue segmentation tasks on five datasets demonstrate that Patho-HPR$^2$ achieves state-of-the-art segmentation performance while substantially reducing inference time, establishing a new paradigm for efficient few-shot WSI segmentation.
\end{abstract}

\begin{links}
    \link{Code}{https://github.com/JSGe-AI/Patho-HPR2}
    %\link{Extended version}{https://aaai.org/example/extended-version}
\end{links}

%======================================
\begin{figure}[!t]
\centering
\includegraphics[width=1.0\columnwidth]{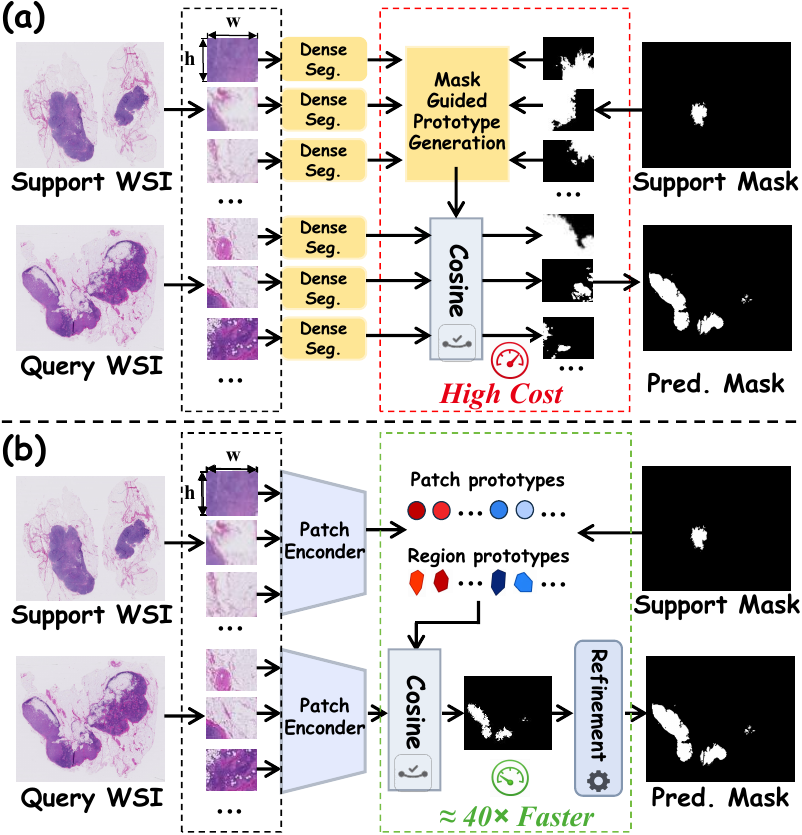} 
\caption{Complete-WSI few-shot segmentation paradigms.
(a) Conventional methods use costly pixel-level support--query reasoning.
(b) Patho-HPR$^2$ uses hierarchical prototype reasoning over patch features, achieving ${\sim}40\times$ faster post-encoder inference.}
\label{fig1}
\end{figure}
%======================================

\section{Introduction}
\label{sec:introduction}

Whole-slide image (WSI) segmentation is a fundamental task in computational pathology, providing essential information for quantitative tissue analysis \cite{gao2025smmile,jiao2021deep} and clinical decision support \cite{bulten2020automated,steiner2018impact,wu2026modeling}. However, a WSI typically contains billions of pixels and exhibits substantial pathological heterogeneity. 
Pixel-level annotation of complete WSIs is labor-intensive and requires specialized pathological expertise, substantially limiting the development of fully supervised segmentation models \cite{cao2021swin,liu2024swin}. 
Few-shot segmentation offers a promising alternative by transferring segmentation knowledge from only one or a few annotated support samples to unseen query images \cite{shaban2017one,zhang2020sg}.

Existing few-shot segmentation methods transfer support knowledge through prototype-based classification \cite{ouyang2020self} or support--query correspondence modeling \cite{lin2023few}.
Although effective on natural images and small medical images, they cannot be directly applied to complete WSIs because gigapixel slides exceed the capacity of a single forward pass.
In practice, a complete WSI must be divided into numerous fixed-size patches, each processed independently at the pixel level \cite{hou2016patch,van2021hooknet}.
This patch-wise strategy fragments tissue structures, loses long-range context, poorly handles the scale heterogeneity of pathological regions, and may cause discontinuities during WSI reconstruction.
Although accurate boundaries remain important, dense inference at every pixel is computationally expensive and may divert modeling capacity from global tissue organization, as illustrated in Fig.~\ref{fig1}(a).
Therefore, complete-WSI few-shot segmentation requires a lightweight and compact inference paradigm rather than a direct extension of conventional pixel-level pipelines.

Recent advances in pathology foundation \cite{lu2024visual,chen2024towards,zhang2026care} provide an opportunity to address this challenge. Embeddings extracted by pretrained pathology foundation models are increasingly used as reusable preprocessing representations for task-specific segmentation decoders or lightweight prediction heads.
By partitioning a WSI into fine-grained patches and encoding them with a pretrained pathology encoder, a gigapixel slide can be represented as a computationally manageable spatial feature map, where each feature vector corresponds to a tissue patch at its original slide location.
Compared with dense pixel-level representations, this patch-level feature map preserves semantically rich local pathological information while substantially reducing the number of inference units.
\textit{This motivates us to replace dense prediction over billions of pixel locations with fine-grained patch-level prototype reasoning across the complete WSI.}
This paradigm, however, introduces three challenges.
First, substantial intra-class heterogeneity makes a single class prototype insufficient to represent diverse pathological appearances.
Second, independently classifying patches ignores spatial continuity and tissue organization among neighboring regions \cite{chen2022scaling}.
Third, mapping fixed-size patch predictions back to the WSI produces block-shaped or staircase-like boundaries. 

To this end, we propose \textbf{Patho-HPR$^2$}, an efficient few-shot segmentation framework for complete WSIs, as illustrated in Fig.~\ref{fig1}(b). We refer to its general patch-feature-level inference paradigm as \textbf{Patho}. This paradigm replaces dense pixel-level inference with reasoning over compact patch representations and is compatible with different support--query modeling mechanisms. Building upon Patho, Patho-HPR$^2$ further incorporates hierarchical prototype reasoning and lightweight image-guided boundary refinement. Specifically, the framework first uses an encoder to extract patch representations from the support and query WSIs, and labels each support patch as foreground or background according to its foreground proportion. Patho-HPR$^2$ then performs prototype reasoning at two complementary levels: patch-level reasoning captures local pathological morphologies, while adaptive region-level reasoning models spatially coherent tissue structures. At both levels, foreground and background prototypes derived from the support WSI are matched with the query representations to generate patch- and region-level predictions. The region-level predictions are propagated to their constituent patches, fused with the patch-level predictions, and mapped back to the original coordinates to form a complete WSI-level probability map. Finally, the boundary refinement module corrects the blocky and staircase-like boundaries introduced by patch-wise reconstruction, without additional training or dense pixel-level feature inference.

Our main contributions are summarized as follows:
\begin{itemize}
\item We propose Patho-HPR$^2$, an efficient few-shot segmentation framework for complete WSIs. Its general Patho paradigm replaces dense pixel-level processing with patch-feature-level reasoning and is compatible with different support--query modeling methods. To the best of our knowledge, this is the first work to systematically investigate few-shot segmentation at the WSI-level.

\item We construct patch-level and adaptive region-level prototypes to represent local morphological diversity and spatially coherent tissue structures, respectively, and further improve contour quality through boundary refinement.

\item We comprehensively evaluate Patho-HPR$^2$ on 11 tissue segmentation tasks across 5 datasets in terms of segmentation accuracy, computational efficiency, and out-of-distribution generalization. Experimental results demonstrate that Patho-HPR$^2$ achieves superior segmentation performance while substantially reducing inference time.
\end{itemize}

\section{Preliminaries}
\label{sec:preliminaries}

% \vspace{1mm}
\noindent\textbf{Problem Formulation.} We adopt an episode-level one-shot segmentation setting for complete WSIs. 
Each episode contains one fully annotated support WSI pair $(I_s, M_s)$ and one query WSI $I_q$, where $M_s$ denotes the complete binary annotation of the target tissue. During training, the query annotation $M_q$ is used solely to compute the optimization loss and does not participate in support construction or prediction. During inference, $M_q$ is unavailable, and the model predicts
\begin{equation}
\hat{M}_q = F_{\theta}(I_q \mid I_s, M_s),
\end{equation}
where $F_{\theta}$ denotes the few-shot segmentation model. Here, one-shot refers to the availability of exactly one annotated support WSI for each query episode, rather than to the total number of annotated WSIs used during episodic training.

% \vspace{1mm}
\noindent\textbf{Patch-Level WSI Representation}.
Because a gigapixel WSI cannot be processed directly, the tissue area of $I_u$, where $u\in\{s,q\}$, is partitioned into $N_u$ fine-grained patches. Each patch $p_i^u$ is encoded by a frozen pathology foundation model $E(\cdot)$ while retaining its original spatial coordinate $\mathbf{c}_i^u$:
\begin{equation}
\mathcal{X}_u
=
\left\{
(\mathbf{x}_i^u,\mathbf{c}_i^u)
\right\}_{i=1}^{N_u},
\qquad
\mathbf{x}_i^u=E(p_i^u).
\label{eq:patch_wsi_representation}
\end{equation}
This spatial feature map reduces inference units from pixels to patches while preserving the slide-level spatial layout, providing the basis for hierarchical prototype reasoning.

\begin{figure*}[t]
\centering
\includegraphics[width=1.0\linewidth]{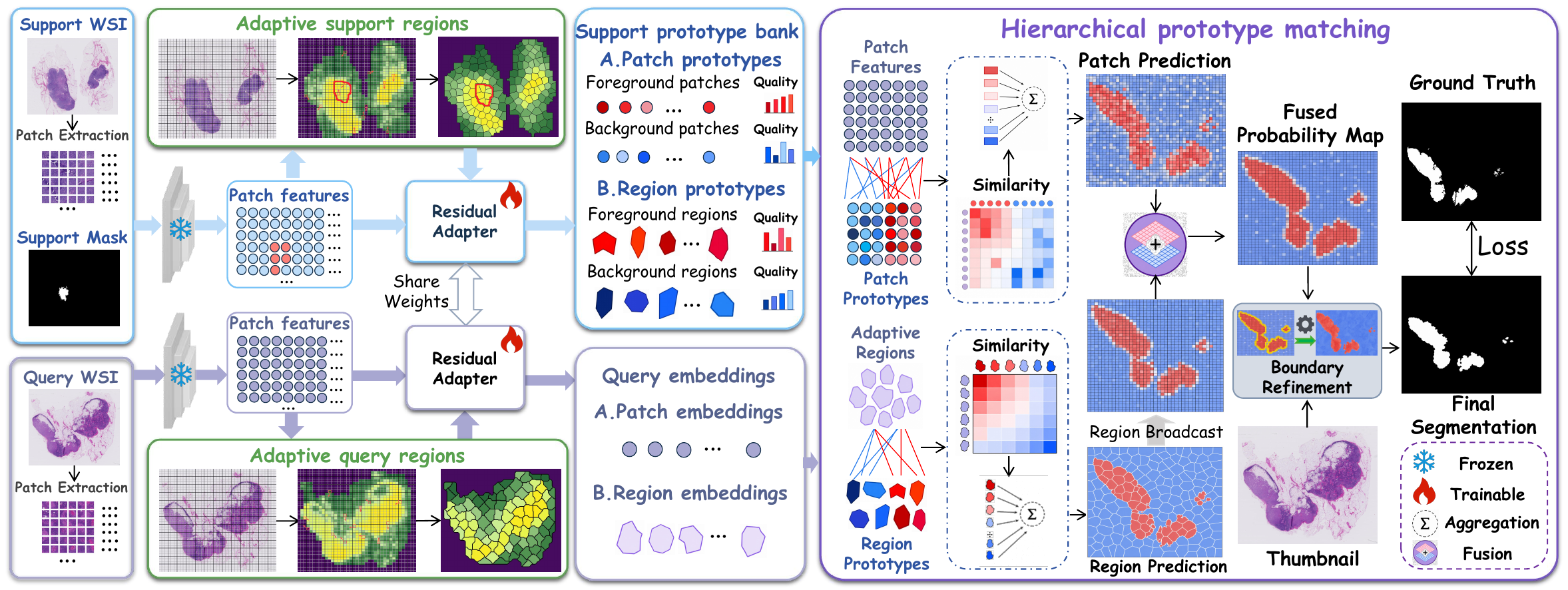}
\caption{Overview of Patho-HPR$^2$. Patch- and adaptive region-level prototypes from the support WSI guide hierarchical matching on the query WSI, followed by prediction fusion and image-guided boundary refinement.}

\label{fig2}
\end{figure*}
%%%%% SU-Net Architecture%%%%%

\section{Method}

\subsection{Overall Framework}
\label{sec:overall_framework}

As illustrated in Fig.~\ref{fig2}, Patho-HPR$^2$ is a hierarchical prototype reasoning framework for few-shot segmentation of complete WSIs. Given a support pair $(I_s,M_s)$ and a query WSI $I_q$, Patho-HPR$^2$ predicts the query segmentation mask $\hat{M}_q$ through three stages: hierarchical representation and prototype construction, hierarchical prototype matching and fusion, and image-guided boundary refinement.

First, the support and query WSIs are partitioned into fine-grained patches and encoded by a frozen pathology foundation model. Spatially adjacent and semantically similar patches are grouped into adaptive regions, whose representations are obtained by aggregating patch features. Support region construction is constrained by the annotation to reduce foreground--background mixing, whereas query regions are generated without labels. A shared lightweight Residual Adapter maps patch- and region-level representations into a task-specific feature space, from which foreground and background prototype banks are constructed at both levels.

During query inference, patch- and region-level query representations are matched with their corresponding support prototypes using quality-aware prototype matching. Region-level predictions are propagated to their constituent patches and fused with patch-level predictions. The patch branch preserves fine-grained local morphology, while the region branch provides spatially coherent tissue context.

Finally, the fused patch probabilities are reconstructed at their original spatial coordinates to form a complete WSI-level probability map. A spatially aligned RGB thumbnail then guides the refinement of uncertain boundary regions, improving contour alignment with local tissue transitions while preserving confident predictions.

\subsection{Hierarchical Representation and Support Prototype Bank Construction}
\label{sec:hierarchical_representation}

WSIs exhibit substantial morphological heterogeneity, making local appearance and regional tissue structure complementary for segmentation. Patch-level representations preserve fine-grained morphology, whereas region-level representations provide more stable spatial context. Patho-HPR$^2$ therefore constructs hierarchical representations and foreground/background prototype banks at both levels.

% \vspace{1mm}
\noindent\textbf{Foundation Feature Encoding and Residual Adaptation.} For a support or query WSI $I_u$, where $u\in{s,q}$, the tissue area is partitioned into $N_u$ patches. A frozen pathology foundation model $E(\cdot)$ extracts their representations:

\begin{equation}
\mathbf{x}_i^u=E(p_i^u),
\qquad i=1,\ldots,N_u,
\label{eq:foundation_feature}
\end{equation}

where $p_i^u$ and $\mathbf{x}_i^u\in\mathbb{R}^{d}$ denote the $i$-th patch and its feature, respectively. The encoder remains frozen to preserve pretrained pathological knowledge and avoid overfitting under limited supervision.

To adapt generic foundation features to prototype matching, we introduce a lightweight Residual Adapter:

\begin{equation}
A_{\phi}(\mathbf{v})
=
\mathbf{v}
+
W_{\mathrm{up}}
\operatorname{GELU}
\left(
W_{\mathrm{down}}\operatorname{LN}(\mathbf{v})
\right),
\label{eq:adapter}
\end{equation}

where $\operatorname{LN}(\cdot)$ denotes layer normalization, and $W_{\mathrm{down}}$ and $W_{\mathrm{up}}$ are bottleneck projections. The adapter is shared across support/query WSIs and patch/region levels, aligning representations in a task-specific space with few parameters.

% \vspace{1mm}
\noindent\textbf{Support--Query Adaptive Region Construction.} To incorporate tissue-level context, Patho-HPR$^2$ groups adjacent, semantically similar patches into adaptive regions. For the support WSI, the annotation constrains foreground and background patches to be organized separately, reducing cross-class mixing. Query regions are constructed without annotations using feature similarity and spatial relationships.

For a region $\mathcal{R}_k^u$, its representation is obtained by aggregating the normalized features of its constituent patches:

\begin{equation}
\mathbf{r}_k^u
=
\operatorname{Norm}
\left(
\frac{1}{|\mathcal{R}_k^u|}
\sum_{i\in\mathcal{R}_k^u}
\operatorname{Norm}(\mathbf{x}_i^u)
\right),
\label{eq:region_feature}
\end{equation}

where $\mathcal{R}_k^u$ denotes the set of patches in region $k$. The adapted patch- and region-level representations are denoted by
$\mathbf{z}_i^u=A_{\phi}(\mathbf{x}_i^u)$ and
$\mathbf{h}_k^u=A_{\phi}(\mathbf{r}_k^u)$, respectively.

% \vspace{1mm}
\noindent\textbf{Hierarchical Support Prototype Banks.} Rather than representing each class with a centroid, Patho-HPR$^2$ retains multiple foreground and background prototypes to capture diverse pathological appearances. At the patch level, support patches are labeled as foreground, background, or ambiguous according to their foreground proportions in the mask. Ambiguous patches are excluded, and the remaining features form the class-specific patch prototype banks:

\begin{equation}
\mathcal{P}_p^c
=
\left\{
(\mathbf{p}_{j}^{p,c},q_{j}^{p,c})
\mid
y_j^p=c
\right\},
\qquad c\in\{0,1\},
\label{eq:patch_bank}
\end{equation}

where $\mathbf{p}_{j}^{p,c}$ is a normalized patch prototype and $q_j^{p,c}$ denotes its reliability estimated from annotation purity.

Similarly, region prototypes are constructed from the semantic evidence within each support region:

\begin{equation}
\mathcal{P}_r^c
=
\left\{
(\mathbf{p}_{j}^{r,c},q_{j}^{r,c})
\mid
y_j^r=c
\right\},
\qquad c\in\{0,1\},
\label{eq:region_bank}
\end{equation}

where $\mathbf{p}_{j}^{r,c}$ and $q_j^{r,c}$ denote the normalized region prototype and its reliability score. The resulting banks
$\mathcal{P}_p^{fg}$, $\mathcal{P}_p^{bg}$,
$\mathcal{P}_r^{fg}$, and $\mathcal{P}_r^{bg}$
provide complementary local and regional evidence for subsequent quality-aware prototype matching.

\subsection{Hierarchical Prototype Matching and Prediction Fusion}
\label{sec:hierarchical_matching}

Given the hierarchical prototype banks, Patho-HPR$^2$ performs quality-aware matching at the patch and region levels. It aggregates prototypes by query--prototype similarity and reliability, followed by cross-level prediction fusion.

% \vspace{1mm}
\noindent\textbf{Patch-Level Prototype Matching.} For a query patch representation $\mathbf{z}_i^q$, we denote its normalized feature as
$\bar{\mathbf{z}}_i^q=\operatorname{Norm}(\mathbf{z}_i^q)$.
Its similarity to the $j$-th patch prototype of class $c\in\{0,1\}$ is computed as

\begin{equation}
s_{ij}^{p,c}
=
\tau
(\bar{\mathbf{z}}_i^q)^{\top}
\mathbf{p}_{j}^{p,c},
\label{eq:patch_similarity}
\end{equation}

where $\tau$ is a learnable temperature parameter. Prototype quality is incorporated as a reliability prior:

\begin{equation}
\alpha_{ij}^{p,c}
=
\operatorname{softmax}_{j}
\left(
s_{ij}^{p,c}
+
\beta\log q_j^{p,c}
\right),
\label{eq:patch_quality_attention}
\end{equation}

where $q_j^{p,c}$ denotes prototype quality and $\beta$ controls its weight. The class score is:
\begin{equation}
g_i^{p,c}
=
\sum_j
\alpha_{ij}^{p,c}
s_{ij}^{p,c}.
\label{eq:patch_class_score}
\end{equation}

Patch-level logits are denoted by
$\boldsymbol{\ell}_i^p=[g_i^{p,0},g_i^{p,1}]$.
This quality-aware aggregation emphasizes representative and reliable support patterns while suppressing noisy prototypes.

% \vspace{1mm}
\noindent\textbf{Region-Level Prototype Matching.} To incorporate spatially coherent tissue context, the same matching procedure is applied to query regions. Let
$\bar{\mathbf{h}}_k^q=\operatorname{Norm}(\mathbf{h}_k^q)$
denote the normalized representation of query region $k$. Its similarity to the $j$-th region prototype is

\begin{equation}
s_{kj}^{r,c}
=
\tau
(\bar{\mathbf{h}}_k^q)^{\top}
\mathbf{p}_{j}^{r,c}.
\label{eq:region_similarity}
\end{equation}

The quality-aware aggregation weight and region-level class score are computed as

\begin{equation}
\alpha_{kj}^{r,c}
=
\operatorname{softmax}_{j}
\left(
s_{kj}^{r,c}
+
\beta\log q_j^{r,c}
\right),
\label{eq:region_quality_attention}
\end{equation}

\begin{equation}
g_k^{r,c}
=
\sum_j
\alpha_{kj}^{r,c}
s_{kj}^{r,c}.
\label{eq:region_class_score}
\end{equation}

The region-level logits are denoted by
$\boldsymbol{\ell}_k^r=[g_k^{r,0},g_k^{r,1}]$
and are propagated to patches within the corresponding region:

\begin{equation}
\widetilde{\boldsymbol{\ell}}_i^r
=
\boldsymbol{\ell}_{\pi(i)}^r,
\label{eq:region_broadcast}
\end{equation}

where $\pi(i)$ denotes the region containing patch $i$. Region-level matching provides stable contextual evidence and reduces isolated predictions caused by appearance variations.

% \vspace{1mm}
\noindent\textbf{Cross-Level Prediction Fusion.}
Patch-level predictions preserve fine-grained local morphology, whereas region-level predictions improve semantic consistency and spatial coherence. Their logits are fused as

\begin{equation}
\boldsymbol{\ell}_i
=
\lambda_p\boldsymbol{\ell}_i^p
+
\lambda_r\widetilde{\boldsymbol{\ell}}_i^r,
\qquad
\lambda_p+\lambda_r=1,
\label{eq:logit_fusion}
\end{equation}

where $\lambda_p$ and $\lambda_r$ control the contributions of the two levels. The foreground probability is obtained as
$P_i^{fg}=\operatorname{Softmax}(\boldsymbol{\ell}_i)_1$.
The fused probabilities are subsequently reconstructed into a complete WSI-level probability map.

%-------------------------------------------------------------
\begin{table*}[t]
\centering

\resizebox{\textwidth}{!}{%
\begin{tabular}{llccccccccc}
\toprule
\multicolumn{2}{c}{\textbf{Method}} &
\multicolumn{3}{c}{\textbf{CAMELYON16}} &
\multicolumn{3}{c}{\textbf{TCGA-LUAD}} &
\multicolumn{3}{c}{\textbf{TCGA-LUSC}} \\
\cmidrule(lr){1-2}
\cmidrule(lr){3-5}
\cmidrule(lr){6-8}
\cmidrule(l){9-11}

& & \textbf{Dice (\%)} $\uparrow$ & \textbf{IoU (\%)} $\uparrow$ & \textbf{Time} $\downarrow$ &
\textbf{Dice (\%)} $\uparrow$ & \textbf{IoU (\%)} $\uparrow$ & \textbf{Time} $\downarrow$ &
\textbf{Dice (\%)} $\uparrow$ & \textbf{IoU (\%)} $\uparrow$ & \textbf{Time} $\downarrow$ \\
\midrule

\multirow{2}{*}{PANet}
& Base
& $38.39 \pm 4.63$ & $27.93 \pm 3.83$ & 65.49
& $68.39 \pm 3.22$ & $54.13 \pm 3.19$ & 55.67
& $68.33 \pm 3.21$ & $53.70 \pm 3.52$ & 56.73 \\

& \pathoshade +Patho
& \pathoshade $52.04 \pm 11.71$
& \pathoshade $42.06 \pm 11.18$
& \pathoshade 49.03
& \pathoshade $72.82 \pm 7.02$
& \pathoshade $59.93 \pm 7.94$
& \pathoshade 43.09
& \pathoshade $67.35 \pm 8.09$
& \pathoshade $53.89 \pm 7.87$
& \pathoshade 43.15 \\

\multirow{2}{*}{ALPNet}
& Base
& $38.52 \pm 9.09$ & $28.61 \pm 7.02$ & 94.66
& $66.65 \pm 1.71$ & $52.27 \pm 1.44$ & 76.17
& $68.02 \pm 1.99$ & $53.39 \pm 2.23$ & 77.68 \\

& \pathoshade +Patho
& \pathoshade $62.51 \pm 9.64$
& \pathoshade $51.22 \pm 10.12$
& \pathoshade 48.98
& \pathoshade $72.03 \pm 4.65$
& \pathoshade $58.83 \pm 5.48$
& \pathoshade 43.09
& \pathoshade $70.79 \pm 6.36$
& \pathoshade $57.52 \pm 6.61$
& \pathoshade 43.13 \\

\multirow{2}{*}{RPT}
& Base
& $55.54 \pm 7.87$ & $42.73 \pm 6.79$ & 131.57
& $70.07 \pm 2.21$ & $56.71 \pm 2.33$ & 133.20
& $68.35 \pm 2.36$ & $53.94 \pm 2.28$ & 136.22 \\

& \pathoshade +Patho
& \pathoshade $68.48 \pm 7.12$
& \pathoshade $57.26 \pm 7.51$
& \pathoshade 49.43
& \pathoshade $74.62 \pm 3.64$
& \pathoshade $62.32 \pm 4.17$
& \pathoshade 43.54
& \pathoshade $77.78 \pm 5.42$
& \pathoshade $66.38 \pm 6.57$
& \pathoshade 43.46 \\
\addlinespace[1pt]

\multirow{2}{*}{CATNet}
& Base
& $54.34 \pm 7.48$ & $41.50 \pm 6.54$ & 90.85
& $72.53 \pm 3.02$ & $59.08 \pm 3.04$ & 79.23
& $72.99 \pm 3.78$ & $59.59 \pm 4.27$ & 80.40 \\

& \pathoshade +Patho
& \pathoshade $72.13 \pm 7.39$
& \pathoshade $61.07 \pm 7.61$
& \pathoshade 49.02
& \pathoshade $75.78 \pm 3.45$
& \pathoshade $63.89 \pm 3.56$
& \pathoshade 43.07
& \pathoshade $77.91 \pm 4.22$
& \pathoshade $66.13 \pm 5.04$
& \pathoshade 43.16 \\

\multirow{2}{*}{GMRD}
& Base
& $50.52 \pm 3.98$ & $38.36 \pm 3.69$ & 100.27
& $67.51 \pm 3.42$ & $53.58 \pm 3.67$ & 80.67
& $68.84 \pm 1.90$ & $55.01 \pm 2.24$ & 84.24 \\

& \pathoshade +Patho
& \pathoshade $72.17 \pm 6.77$
& \pathoshade $60.73 \pm 7.30$
& \pathoshade 49.16
& \pathoshade $74.89 \pm 4.11$
& \pathoshade $62.71 \pm 4.67$
& \pathoshade 43.21
& \pathoshade $77.98 \pm 4.04$
& \pathoshade $66.51 \pm 4.81$
& \pathoshade 43.33 \\
\addlinespace[1pt]

\multirow{2}{*}{DSPNet}
& Base
& $41.37 \pm 1.78$ & $29.96 \pm 1.80$ & 78.91
& $68.71 \pm 3.10$ & $54.62 \pm 3.22$ & 65.60
& $67.79 \pm 3.01$ & $53.17 \pm 2.85$ & 67.87 \\

& \pathoshade +Patho
& \pathoshade $70.43 \pm 6.74$
& \pathoshade $59.11 \pm 7.09$
& \pathoshade 49.24
& \pathoshade $76.79 \pm 3.73$
& \pathoshade $65.02 \pm 3.83$
& \pathoshade 43.29
& \pathoshade $78.77 \pm 3.99$
& \pathoshade $67.48 \pm 4.95$
& \pathoshade 43.41 \\

\multirow{2}{*}{CoW}
& Base
& $45.50 \pm 8.36$ & $33.55 \pm 7.13$ & 127.00
& $62.16 \pm 2.23$ & $47.79 \pm 2.55$ & 104.35
& $65.80 \pm 4.49$ & $52.07 \pm 4.77$ & 112.34 \\

& \pathoshade +Patho
& \pathoshade $63.19 \pm 9.00$
& \pathoshade $51.79 \pm 9.38$
& \pathoshade 49.68
& \pathoshade $72.44 \pm 3.95$
& \pathoshade $59.71 \pm 4.47$
& \pathoshade 45.06
& \pathoshade $73.16 \pm 3.14$
& \pathoshade $60.28 \pm 3.63$
& \pathoshade 43.68 \\

\midrule

\multirow{2}{*}{Patho-HPR$^2$}

& HPR
& $73.82 \pm 7.29$ & $62.36 \pm 8.16$ & 49.12
& $78.98 \pm 3.74$ & $67.76 \pm 4.19$ & 43.20
& $79.77 \pm 3.70$ & $68.45 \pm 4.68$ & 43.31 \\

& HPR$^2$
& $\mathbf{75.83 \pm 6.98}$ & $\mathbf{65.10 \pm 7.66}$ & 52.67
& $\mathbf{79.66 \pm 3.75}$ & $\mathbf{68.76 \pm 4.18}$ & 48.29
& $\mathbf{80.57 \pm 3.49}$ & $\mathbf{69.61 \pm 4.43}$ & 48.21 \\

\bottomrule
\end{tabular}%
}
\caption{Quantitative comparison on three in-distribution datasets. \textit{Base} denotes the original pixel-level implementation, while \textit{+Patho} denotes its integration into the proposed patch-feature-level inference framework. HPR and HPR$^2$ represent the models without and with boundary refinement, respectively. Inference time is reported in seconds. Bold values indicate the best results.}
\label{tab1}
\end{table*}

\subsection{Boundary Refinement}
\label{sec:image_guided_refinement}

Although hierarchical prototype matching provides reliable predictions, its spatial resolution is limited by patch sampling. Reconstructing patch-level predictions may produce blocky or staircase-like boundaries. To address this issue, Patho-HPR$^2$ employs a lightweight image-guided refinement module during inference, without additional training.

% \vspace{1mm}
\noindent\textbf{Coordinate-Aware Probability Reconstruction.} After hierarchical prediction fusion, each query patch has a foreground probability $P_i^{fg}$ and a spatial coordinate $\mathbf{c}_i^q$. These predictions are reconstructed into a continuous WSI-level probability map while preserving spatial arrangement:

\begin{equation}
\mathbf{P}_q
=
\mathcal{R}
\left(
\{(P_i^{fg},\mathbf{c}_i^q)\}_{i=1}^{N_q}
\right),
\label{eq:probability_reconstruction}
\end{equation}

where $\mathcal{R}(\cdot)$ denotes coordinate-aware reconstruction and $\mathbf{P}_q$ is the reconstructed foreground probability map. Reconstruction follows the original patch coordinates and tissue connectivity, avoiding interpolation across spatially disconnected tissue regions.

% \vspace{1mm}
\noindent\textbf{Boundary-Aware Refinement Region Localization.} Because the reconstructed boundaries may remain coarse, refinement is restricted to uncertain regions around the contour. A binary mask is obtained by thresholding $\mathbf{P}_q$:

\begin{equation}
\mathbf{M}_q^0
=
\mathbb{I}
(\mathbf{P}_q\geq\eta),
\label{eq:initial_mask}
\end{equation}

where $\eta$ is the foreground threshold. An editable boundary band is then obtained via morphological operations:

\begin{equation}
\mathbf{B}_q
=
\operatorname{Dilate}(\mathbf{M}_q^0)
\oplus
\operatorname{Erode}(\mathbf{M}_q^0),
\label{eq:boundary_band}
\end{equation}

where $\oplus$ denotes exclusive-or. Restricting refinement to $\mathbf{B}_q$ preserves foreground and background predictions.

\subsubsection{Image-Guided Probability Refinement}
\label{sec:image_guided_probability_refinement}

Let $\mathbf{T}_q$ denote the RGB thumbnail spatially aligned with $\mathbf{P}_q$. Using $\mathbf{T}_q$ as guidance, image-guided filtering encourages probability transitions to follow local tissue appearance while preserving boundaries aligned with tissue changes. The probability map is updated only within the editable boundary band:

\begin{equation}
\mathbf{P}_q^{ref}(i)
=
\mathbf{B}_q(i)\mathbf{Q}_q(i)
+
(1-\mathbf{B}_q(i))\mathbf{P}_q(i),
\label{eq:refined_probability}
\end{equation}

where $\mathbf{Q}_q$ is the image-guided filtered probability map. The final segmentation mask is obtained by thresholding and lightweight morphological post-processing:

\begin{equation}
\hat{\mathbf{M}}_q
=
\operatorname{Morph}
\left(
\mathbb{I}
(\mathbf{P}_q^{ref}\geq\eta)
\right),
\label{eq:final_mask}
\end{equation}

where $\operatorname{Morph}(\cdot)$ removes small isolated regions. This training-free module improves boundary localization while preserving the primary semantic structure.

\subsection{Training and Inference Strategy}
\label{sec:training_inference}

Patho-HPR$^2$ is trained under the one-shot WSI segmentation setting using episodic learning. In each training episode, one annotated support WSI pair $(I_s, M_s)$ and one query WSI $I_q$ for the same target tissue are sampled without replacement from the training split, ensuring that they correspond to different slides. When multiple slides from the same patient are available, they are assigned to the same split to prevent patient-level leakage. The support annotation is used only to construct the hierarchical prototype banks, whereas the query annotation is used only for optimization.

During training, the pathology foundation model remains frozen. Only the lightweight Residual Adapter and matching-related parameters, including the temperature parameter $\tau$, are optimized. Let $\ell_i$, $p_i$, and $y_i$ denote the fused logits, predicted foreground probability, and ground-truth label of query patch $i$, respectively. The model is optimized using cross-entropy and Dice losses:
\begin{equation}
\mathcal{L}
=
\lambda_{\mathrm{CE}}\mathcal{L}_{\mathrm{CE}}
+
\lambda_{\mathrm{Dice}}\mathcal{L}_{\mathrm{Dice}},
\end{equation}
where
\begin{equation}
\mathcal{L}_{\mathrm{Dice}}
=
1-
\frac{2\sum_i p_i y_i+\epsilon}
{\sum_i p_i+\sum_i y_i+\epsilon}.
\end{equation}
The cross-entropy loss provides patch-level classification supervision, while the Dice loss alleviates foreground--background imbalance.

During inference, a single annotated support WSI is used to construct the hierarchical prototype banks and segment an unlabeled query WSI. No gradient update or model adaptation is performed.

\section{Experiment}

%% 双栏图
%%%%% SU-Net Architecture %%%%%
\begin{figure*}[t]
\centering
\includegraphics[width=1.0\linewidth]{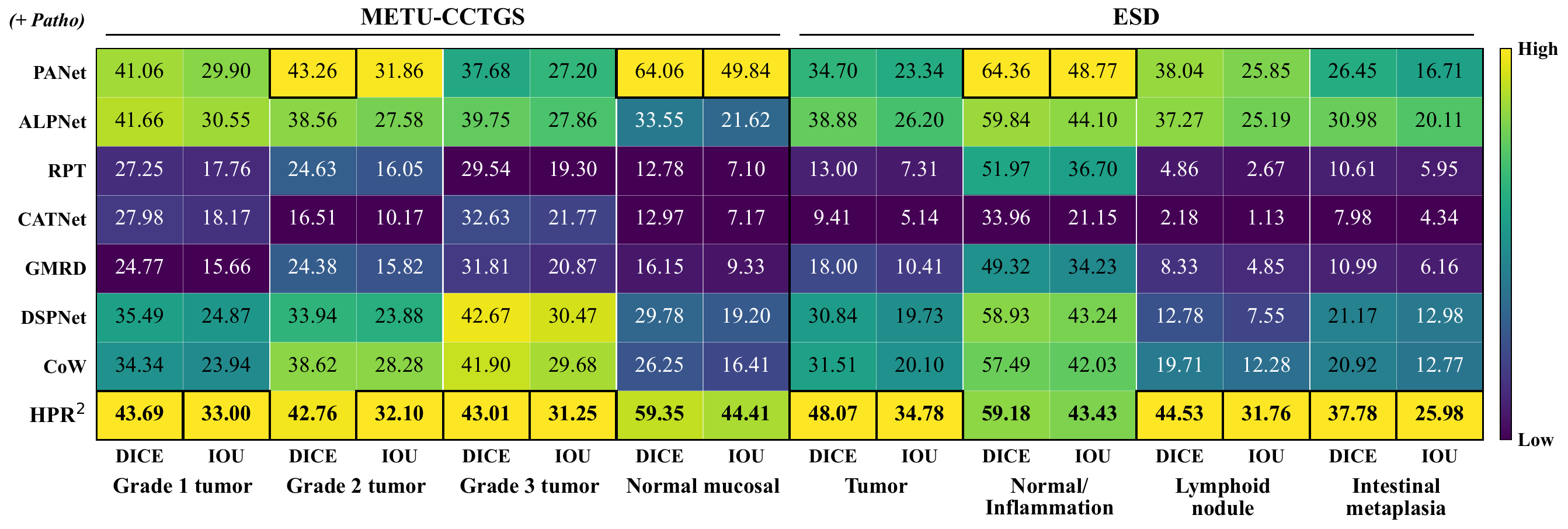}
\caption{Out-of-distribution evaluation on METU-CCTGS and ESD. All compared methods are integrated into the proposed Patho framework, and Dice and IoU scores are reported for each tissue category.}
\label{fig3}
\end{figure*}
%%%%% SU-Net Architecture%%%%%

\begin{figure}[t]
\centering
\includegraphics[width=1.0\columnwidth]{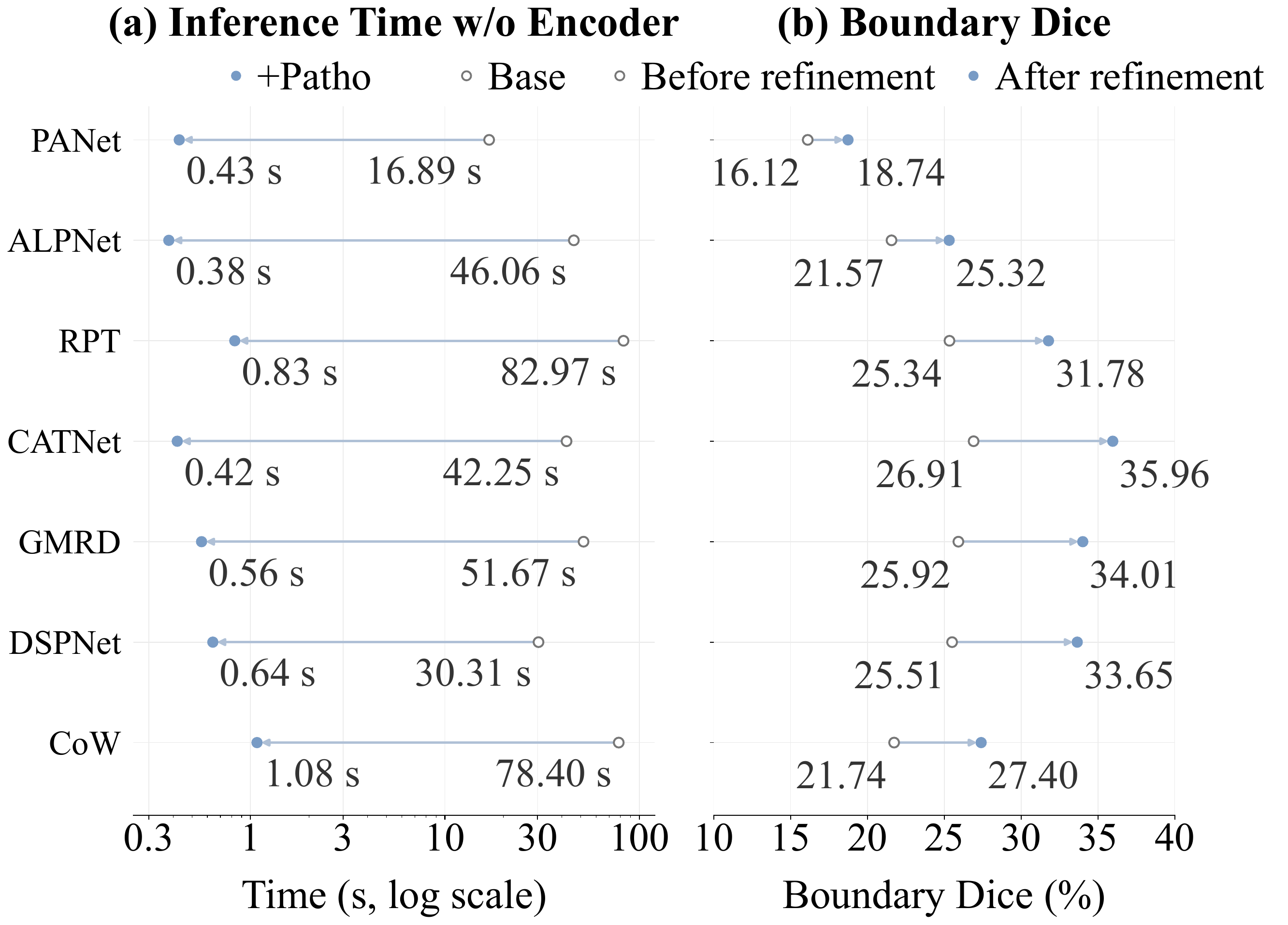} 
\caption{(a) Inference time of \textit{Base} and \textit{+Patho}, excluding pathology encoder computation and shown on a logarithmic scale. (b) Boundary Dice of the \textit{+Patho} variants before and after boundary refinement.}
\label{fig4}
\end{figure}

\subsection{Experimental Setup}
\label{sec:experimental_setup}

\smallskip
\noindent\textbf{Datasets.} We conduct experiments on five public WSI datasets. For in-distribution evaluation, we perform five-fold cross-validation under the 1-shot setting on CAMELYON16\footnote{\url{https://camelyon16.grand-challenge.org/}}, TCGA-LUAD, and TCGA-LUSC\footnote{\url{https://www.cancer.gov/tcga}}, using identical data splits for all methods. After excluding normal slides and slides with extremely small tumor regions, CAMELYON16 retains 100 WSIs with official pixel-level annotations; TCGA-LUAD and TCGA-LUSC contain 93 and 101 WSIs, respectively, annotated by two expert pathologists. For out-of-distribution evaluation, METU-CCTGS \cite{arslan2025colorectal} and ESD \cite{wang2025fully} are used as external validation datasets, comprising 87 and 104 WSIs with publicly available annotations, respectively. No additional training or model adaptation is performed during out-of-distribution evaluation. All experiments are implemented in PyTorch and conducted on a NVIDIA RTX PRO 5000 GPU. 
% Further details on the datasets and evaluation protocol are provided in Appendix~A.

\smallskip
\noindent\textbf{Implementation Details.}
For fair comparison, all methods use UNI v2 \cite{chen2024towards} as the encoder. Patho-HPR$^2$ employs a shared residual adapter for patch- and region-level features, with approximately 1.58M trainable parameters. The corresponding prediction weights are set to 0.8 and 0.2. We train the model for 20 epochs with 100 randomly sampled episodes per epoch, using AdamW and an equally weighted combination of cross-entropy and soft Dice losses. 
% Further details are provided in the the appendix B.

\smallskip
\noindent\textbf{Comparison Methods and Evaluation Metrics.}
We compare Patho-HPR$^2$ with state-of-the-art few-shot segmentation methods, including PANet \cite{wang2019panet}, ALPNet \cite{ouyang2020self}, RPT \cite{zhu2023few}, CATNet \cite{lin2023few}, GMRD \cite{cheng2024few}, DSPNet \cite{tang2025few}, and CoW \cite{ijcai2025p139}, under a unified protocol. Dice and IoU evaluate segmentation accuracy. Inference time (\textit{Time}) measures GPU runtime for patch feature extraction and model inference, excluding WSI loading to avoid I/O effects. 
% Further details on the comparison methods are provided in Appendix~C.

\subsection{Experimental Results}
\label{sec:experimental_results}

Table~\ref{tab1} compares accuracy, efficiency, and generalizability. \textit{Base} uses patch-wise pixel-level segmentation and mask stitching, while \textit{+Patho} adapts support--query matching to patch-feature-level inference. Across 21 method--dataset combinations, \textit{+Patho} improves Dice in 20/21 and IoU in 21/21 cases, reducing inference time from 55.67--136.22\,s to 43.07--49.68\,s. Patho-HPR$^2$ leads on three in-distribution datasets, achieving Dice scores of 75.83\%, 79.66\%, and 80.57\% and IoU scores of 65.10\%, 68.76\%, and 69.61\%, while outperforming all \textit{Base} implementations in speed.

Fig.~\ref{fig3} evaluates transfer from TCGA-LUSC to METU-CCTGS and ESD. Patho-HPR$^2$ achieves leading or competitive results across most tissue categories, supporting its cross-dataset and cross-tissue generalizability. Despite weaker in-distribution performance, PANet and ALPNet, which have no trainable parameters after encoder freezing, transfer well, suggesting potential benefits of less task-specific optimization. On CAMELYON16, Patho reduces post-encoder inference time (Fig.~\ref{fig4}(a)); shared encoder time is excluded for fair comparison. Boundary refinement improves Boundary Dice for every method (Fig.~\ref{fig4}(b)).

\subsection{Ablation Studies and Parameter Analysis}

\noindent\textbf{Ablation Studies.}
Table~2 evaluates hierarchical prototype matching (HPM), adaptive region prototypes (ARP), and boundary refinement (BR). HPM improves Dice/IoU from 71.79\%/60.23\% to 72.42\%/60.82\%. Replacing rigid regions with ARP further improves scores to 73.82\%/62.36\%, while BR achieves 75.83\%/65.10\%, demonstrating the contribution of each component.

%-----------------------------------------------------
\begin{table}[t]
\centering
\renewcommand{\arraystretch}{1.08}

\begin{tabular}{ccccc}
\toprule
\textbf{HPM} &
\textbf{ARP} &
\textbf{BR} &
\textbf{Dice (\%)} &
\textbf{IoU (\%)} \\
\midrule
-- & -- & -- &
$71.79 \pm 6.78$ &
$60.23 \pm 7.60$ \\

\checkmark & -- & -- &
$72.42 \pm 6.55$ &
$60.82 \pm 7.45$ \\

\checkmark & \checkmark & -- &
$73.82 \pm 7.29$ &
$62.36 \pm 8.16$ \\

\checkmark & \checkmark & \checkmark &
$\mathbf{75.83 \pm 6.98}$ &
$\mathbf{65.10 \pm 7.66}$ \\
\bottomrule
\end{tabular}%
\caption{Component ablation of Patho-HPR$^2$. HPM, ARP, and BR denote hierarchical prototype matching, adaptive region prototypes, and boundary refinement, respectively.}
\label{tab2}
\end{table}
%-----------------------------------------------------

%-----------------------------------------------------
\begin{table}[t]
\centering
\renewcommand{\arraystretch}{1.08}

\begin{tabular}{lcc}
\toprule
\textbf{Parameter Setting} & \textbf{mDice (\%)} & \textbf{mIoU (\%)} \\
\midrule

$\lambda_p=0.7,\ \lambda_r=0.3$
& $77.85 \pm 3.05$
& $67.03 \pm 2.78$ \\

$\lambda_p=0.8,\ \lambda_r=0.2$
& $\mathbf{78.69 \pm 2.05}$
& $\mathbf{67.82 \pm 1.96}$ \\

$\lambda_p=0.9,\ \lambda_r=0.1$
& $78.61 \pm 1.70$
& $67.73 \pm 1.62$ \\

\midrule

SP/SR $=0.8$
& $78.68 \pm 2.05$
& $\mathbf{67.82 \pm 1.96}$ \\

SP/SR $=0.9$
& $\mathbf{78.69 \pm 2.05}$
& $\mathbf{67.82 \pm 1.96}$ \\

SP/SR $=1.0$
& $78.63 \pm 2.12$
& $67.76 \pm 2.05$ \\

\midrule

Region Size $=5$
& $78.56 \pm 2.03$
& $67.64 \pm 1.96$ \\

Region Size $=12$
& $\mathbf{78.69 \pm 2.05}$
& $\mathbf{67.82 \pm 1.96}$ \\

Region Size $=20$
& $78.50 \pm 2.28$
& $67.64 \pm 2.13$ \\

\bottomrule
\end{tabular}
\caption{Hyperparameter sensitivity averaged across three in-distribution datasets.}
\label{tab3}

\end{table}
%-------------------------------------------------

\smallskip
\noindent\textbf{Parameter Analysis.} Table~\ref{tab3} reports hyperparameter sensitivity across three in-distribution datasets. Fusion weights $\lambda_p=0.8$ and $\lambda_r=0.2$ perform best (78.69\% mDice, 67.82\% mIoU), combining patch-level evidence with regional context. Performance remains stable across SP/SR thresholds of 0.8--1.0. A region size of 12 patches performs best, balancing contextual coverage and tissue homogeneity.

\subsection{Qualitative Analysis}
\begin{figure}[t]
\centering
\includegraphics[width=1.0\columnwidth]{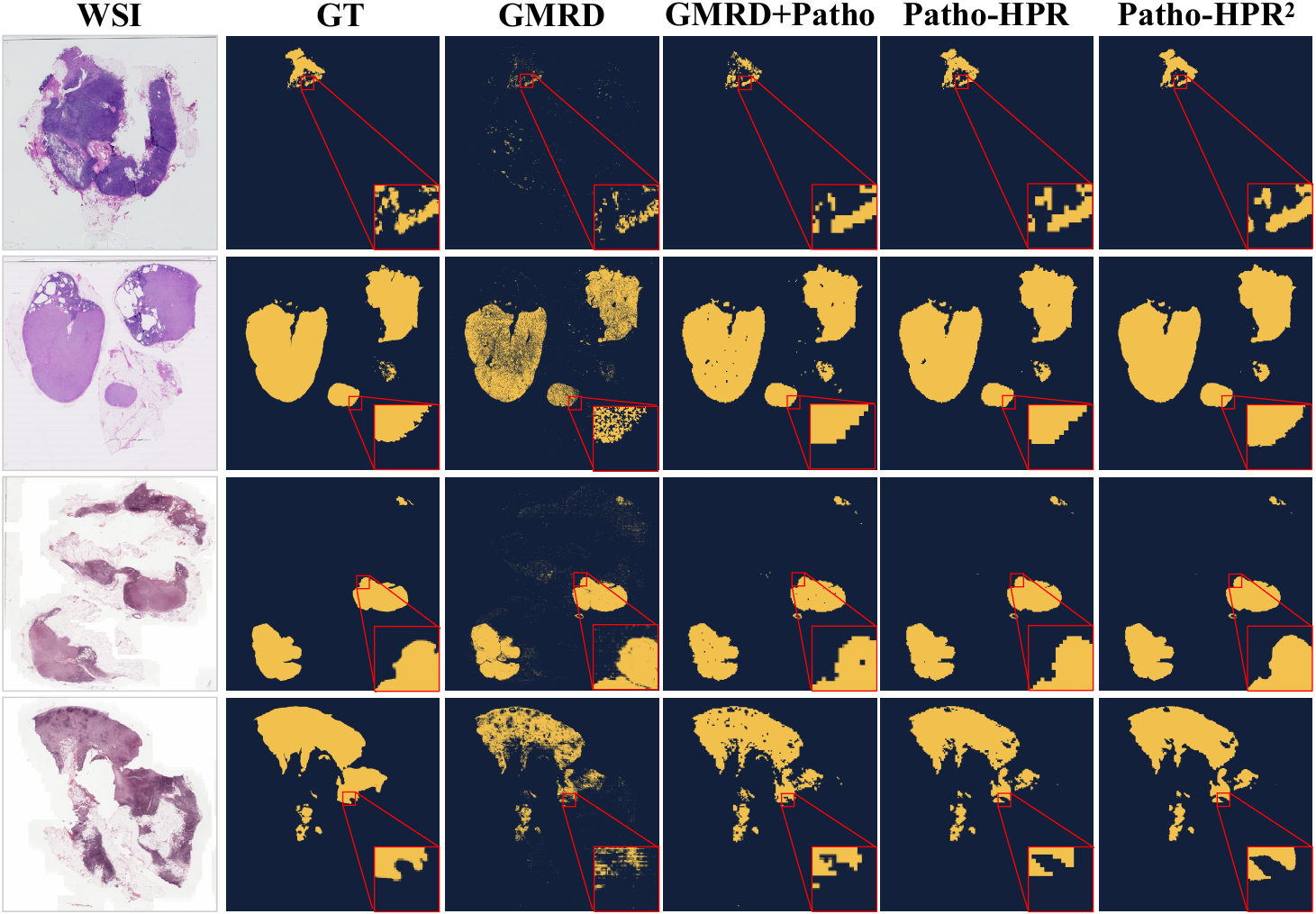} 
\caption{Qualitative analysis. +Patho denotes the results obtained by integrating the corresponding baseline method into Patho. Patho-HPR and Patho-HPR$^2$ denote the predictions before and after boundary refinement, respectively.}
\label{fig5}
\end{figure}

Fig.~\ref{fig5} shows representative complete-WSI segmentation results. GMRD, the best-performing baseline, produces fragmented predictions with missed tumor regions and scattered false positives. GMRD+Patho recovers more complete tumor regions with less noise, supporting Patho's effectiveness and generalizability. Patho-HPR further preserves tumor structure and suppresses noise through hierarchical prediction fusion. Patho-HPR$^2$ refines blocky, staircase-like contours from patch-wise reconstruction, yielding smoother boundaries closer to the ground truth (red boxes).

\section{Related Work}
\label{sec:related_work}

\paragraph{Few-Shot Medical Image Segmentation.}
Data-efficient learning is increasingly explored in medical imaging and healthcare~\cite{he2024exploring,li2025bridging,ge2026thinking}. Few-shot segmentation uses annotated support images to segment unseen queries, typically through prototype-based feature matching. PANet~\cite{wang2019panet} aligns support--query prototypes, while ALPNet~\cite{ouyang2020self} incorporates spatial priors through local prototypes. Subsequent methods introduce regional prototypes and Transformer refinement~\cite{zhu2023few}, cross-masked attention~\cite{lin2023few}, and representative descriptors, prototype refinement, or hard-prototype mining~\cite{cheng2024few,tang2025few,ijcai2025p139}. However, dense pixel-level inference limits WSI scalability. Patho instead performs support--query reasoning over compact patch features for efficient complete-WSI segmentation.

% \vspace{1mm}
\noindent\textbf{WSI Segmentation and Pathology Foundation Models.} Limited by the gigapixel scale of WSIs, segmentation methods \cite{ge2025progis,horst2026cellvit++} perform dense prediction on patches and stitch the resulting masks, leading to high computational costs, fragmented tissue structures, and boundary discontinuities. Pathology foundation models, such as UNI \cite{chen2024towards}, Virchow\cite{vorontsov2024virchow} and Prov-GigaPath \cite{xu2024whole}, learn transferable representations from large-scale histopathology data and exhibit generalization across computational pathology tasks. However, existing studies focus on slide-level classification, retrieval, and representation learning, leaving complete-WSI few-shot segmentation underexplored. Patho-HPR$^2$ structures pretrained patch features spatially and applies hierarchical prototype reasoning for efficient segmentation.

\section{Conclusion}
\label{sec:conclusion}

We proposed Patho-HPR$^2$, which reformulates complete-WSI segmentation as patch-feature-level reasoning via the general Patho paradigm, integrating hierarchical prototypes and image-guided boundary refinement. Across 11 tissue segmentation tasks on five datasets, Patho-HPR$^2$ reduces inference costs while achieving superior accuracy and strong out-of-distribution generalization, enabling efficient few-shot whole-slide segmentation.

\section*{Acknowledgments}
This work was supported by the Noncommunicable Chronic Diseases-National Science and Technology Major Project (2025ZD0544802), the Shaanxi Province Key R\&D Program (2025SF-YBXM-363 and 2024SF-GJHX-32), the Key Research and Development Program of Ningxia Hui Autonomous Region (2023BEG02023), the ``Research on Key Technologies for Full-Chain Intelligent Pathological Diagnosis'' project of the First Affiliated Hospital of Xi'an Jiaotong University (HX202440), the National Natural Science Foundation of China (62676310, 62506291, 62602509), the Xi'an Jiaotong University Kunpeng \& Ascend Center of Cultivation, the Fundamental Research Funds for the Central Universities (Nos. xzy012026032 and xzy012026033), the Royal Society (RGS\textbackslash{}R2\textbackslash{}252688), Cancer Research UK [EDDPMA-May26/100010], and GE HealthCare.

\bibliography{aaai2027}


\end{document}